\documentclass{article}

\usepackage{arxiv}

\usepackage[utf8]{inputenc}
\usepackage[T1]{fontenc}
\usepackage{amsmath}
\usepackage{amssymb}
\usepackage{graphicx}
\usepackage{flafter}
\usepackage{placeins}
\usepackage{booktabs}
\usepackage{multirow}
\usepackage[table]{xcolor}
\usepackage[labelfont=bf]{caption}
\usepackage{url}
\usepackage{cite}
\usepackage{microtype}
\usepackage[colorlinks=true,linkcolor=red,citecolor=blue,urlcolor=blue]{hyperref}

\definecolor{oursrow}{gray}{0.92}

\title{LoFA-T2T2M: Language-only Format Alignment\\for Controllable Text-to-Motion Generation}
\renewcommand{\shorttitle}{LoFA-T2T2M: Language-only Format Alignment}

\author{Yifei Zhu\\
\texttt{yifeizhu@tencent.com}}

\date{}

\hypersetup{
pdftitle={LoFA-T2T2M: Language-only Format Alignment for Controllable Text-to-Motion Generation},
pdfauthor={Yifei Zhu},
pdfkeywords={Text-to-Motion Generation, Controllable Motion Synthesis, Interpretable AI, Large Language Models}
}

\begin{document}
\maketitle

\begin{abstract}
We introduce LoFA (Language-only Format Alignment), a framework that transforms text-to-motion generation by reformulating it as an interpretable language-to-language reasoning task. Rather than directly mapping linguistic input to motion features through a black-box process, LoFA first enters a "thinking phase": generating a structured "think" narrative that explicitly describes the spatial logic and causal dynamics of the movement, and writing a detailed step-by-step script that serves as a convenient interface for further human editing. To achieve ultimate interpretability and editability, we have moved away from traditional VAE latent space codebooks in favor of a fully readable, structured "Action Language". By pre-defining the approximate range of motion for human joints, the LLM can precisely describe or modify movement details for a specific frame or joint, much like writing code. Finally, these detailed motion scripts are rendered into natural, continuous human motion by a meticulously designed diffusion-based executor. By decoupling semantic reasoning from physical execution, LoFA transforms text-to-motion generation into interpretable, editable, and logically grounded language reasoning, followed by physical realization. Experiments demonstrate that this non-black-box Action Language representation not only achieves high motion quality but also empowers users with more direct capabilities for modification and editing.
\end{abstract}


\section{Introduction}

\begin{figure}[b]
\centering
\includegraphics[width=\linewidth]{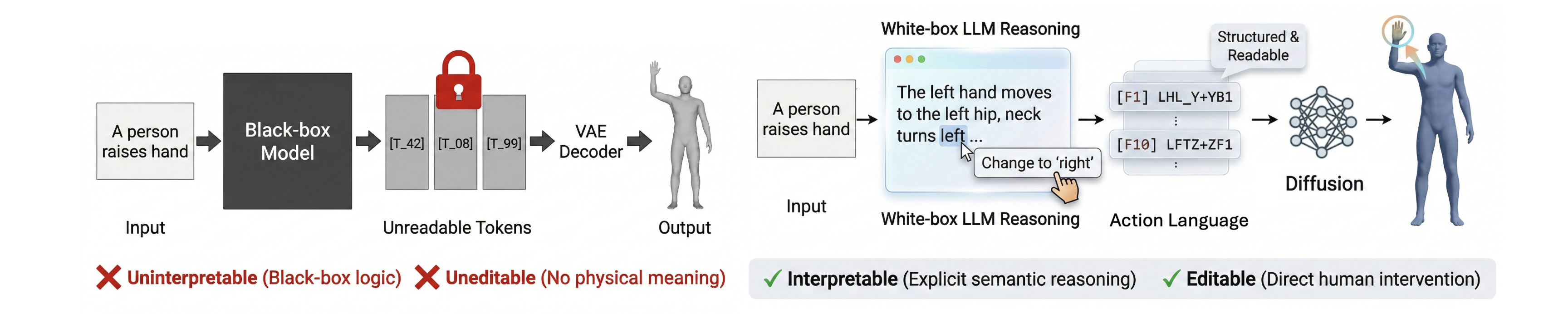}
\caption{\textbf{Overview.} Compared to other methods (left), we transform action generation into a non-black-box problem, making the entire process highly controllable (right).}
\label{fig:overview}
\end{figure}

Text-to-motion generation~\cite{guo2024,huang2024b,jiang2023,wang2024,wu2025,zeng2024,zhang2023b} aims to synthesize realistic, expressive human motion from natural-language descriptions. Recent advances in large language models (LLMs) have shown that they possess strong reasoning abilities and intuitive world knowledge about human activities~\cite{deepseekai2025,deepseekai2025b,openai2024,wei2023}---how actions unfold over time, how specific joints coordinate to achieve complex poses, and how cause and effect govern movement. Ideally, such rich semantic understanding should enable models to plan and synthesize motion in a logical, step-by-step manner. However, the reason why a specific input leads to a particular output remains a complete black box, lacking any intermediate explanatory process and offering no possibility for editing.

Existing LLM-based motion generation methods often reduce the aforementioned reasoning ability to a shallow mapping problem~\cite{huang2024b,jiang2023,wang2024,wu2025}, directly aligning text embeddings with motion tokens or latent representations. This direct mapping leads to a critical modality gap: language operates in a discrete, compositional symbolic space, whereas motion is continuous and governed by physics. As a result, most prior systems fail to capture higher-level semantic coherence and physical constraints. Furthermore, this direct mapping prevents users from editing or modifying the intermediate process, forcing them to simply accept whatever result the model selects.

To address this, we introduce LoFA (Language-only Format Alignment for Text-to-Motion), as shown in Fig.~\ref{fig:overview}, which explicitly exposes and utilizes the LLM's thinking process. Given a user prompt, the model first generates a \texttt{<think>} block---a detailed textual reasoning document describing the spatial trajectories, geometric transitions, and keyframe states of the intended movement. This phase, inspired by chain-of-thought reasoning in LLMs, allows the model to explicitly simulate motion kinematics before encoding it symbolically. The resulting ``motion thought'' is then translated into an Action Language, a compact, readable, structured representation of motion events, which a diffusion-based executor converts into continuous, physically grounded motion.

Through this explicit reasoning stage, LoFA performs motion planning entirely within the linguistic domain before physical realization. This decoupled design not only improves motion quality and physical plausibility but also unlocks fine-grained editability; users can inspect and directly modify the explicit variables within the LLM's ``thoughts'' to precisely adjust joint-level behaviors. The result is a system that fuses linguistic reasoning with physical execution, transforming text-to-motion generation into a transparent, editable, and logically grounded compilation process.

The contribution of the paper can be summarized as follows:
\begin{itemize}
\item We propose LoFA, which reframes motion generation as a language-to-language task, enabling the LLM to conduct all planning entirely within its native text domain.
\item We introduce a structured $<$think$>$ reasoning phase that acts as a transparent compiler for motion generation. Instead of black-box mapping, the LLM explicitly plans keyframe states and spatial trajectories, transforming user prompts into highly interpretable and editable kinematic instructions.
\item We design a readable and executable Action Language that decomposes complex motion into clear, interpretable steps, allowing for precise, local edits just like coding.
\item We present a decoupled executor (a diffusion model) responsible for translating these Action Language scripts into high-fidelity, continuous motion.
\end{itemize}

\section{Related Work}

\subsection{LLM-based Motion Generation}

The integration of LLMs into motion generation has experienced significant growth, driven by their powerful generalization capabilities and emergent synthesis abilities. By leveraging the rich world knowledge embedded in LLMs, researchers have developed diverse approaches that can be broadly categorized into three paradigms based on how language and motion are coupled.

\textbf{(1) Discrete-token paradigm.} Methods of this kind~\cite{guo2024,guo2022b,jiang2023,lu2024,zhu2025} borrow the ``next-token prediction'' mechanism from language modeling. A vector-quantized variational autoencoder~\cite{razavi2019,oord2017} is first employed to encode continuous, high-dimensional motion sequences into discrete motion tokens. A large autoregressive model is then trained jointly on motion and text tokens to model their sequence dynamics. \textbf{(2) Latent-alignment paradigm.} In contrast to the explicit discretization approach, latent-alignment methods~\cite{fan2025,petrovich2022,tevet2022} operate in a continuous semantic space where text and motion are aligned, leveraging contrastive learning or large-scale data to align text and motion embeddings in a shared latent space, enabling text-driven motion generation without an explicit motion codebook. \textbf{(3) Text-script paradigm.} Another line of work~\cite{huang2024b,kim2023,luo2024,wu2024,yazdian2025,yu2024,zhang2024b,zhou2024b} operates purely in the natural-language domain. LLMs generate detailed motion scripts, with affective and postural details, that synthesis modules then render as final animations.

Unlike these methods, which often rely on abstract descriptions and unconstrained downstream renderers, our approach introduces a highly structured Action Language. This language establishes deterministic kinematic bounds and causal relationships between adjacent movements, seamlessly bridging linguistic reasoning with a physically constrained diffusion execution.

\subsection{Word embedding guided motion generation}

Earlier research in text-driven motion synthesis mainly explored direct mappings from conditional inputs (e.g., text or action classes) to motion sequences~\cite{ahn2018,ahuja2019,bhattacharya2021,guo2020,petrovich2021}. Deterministic models such as RNNs~\cite{hochreiter1997} or VAEs~\cite{kingma2013,petrovich2022} often produced overly smooth or blurry motions. Subsequent work introduced stochastic models such as GANs~\cite{goodfellow2014,siyao2022} to improve realism. In recent years, diffusion models~\cite{ho2020,song2020} and autoregressive models have become the dominant paradigms, significantly improving motion quality and diversity.

\textbf{Diffusion models} generate coherent motion sequences from Gaussian noise through iterative denoising~\cite{athanasiou2022,chen2024,chen2023,cong2024,dabral2023,dai2024,fan2024,huang2024,karunratanakul2023,liu2024,lou2023,petrovich2024,shafir2024,tevet2022b,wan2024,wang2023,wang2024b,wang2022,xie2023,yuan2023,zhang2024,zhang2023b,zhou2024}. Large-scale datasets~\cite{lin2024} have also been proposed to support more expressive whole-body motion generation.

\textbf{Autoregressive models} employ VQ-VAE~\cite{oord2017} to discretize continuous, high-dimensional motion into motion ``tokens,'' and then use large Transformer-based~\cite{vaswani2017} autoregressive models~\cite{zhang2023} to predict the next token sequentially, thereby synthesizing complete motion sequences.

Unlike these paradigms that either map text directly to continuous representation or rely on uninterpretable VQ-VAE tokens, our approach bridges the two dominant methodologies. We utilize an LLM to autoregressively plan motion via a structured, readable think process and Action Language.

\section{Methodology}

Our motion synthesis framework is composed of three stages: (1) the thinking stage, which bridges the gap between abstract user prompts by enforcing the LLM to explicitly imagine and describe the kinematics of the individual movements and the transition between such movements; (2) the planning stage, where this structured reasoning is formulated into an executable and highly editable symbolic plan represented by our Action Language; and (3) the synthesis stage, where a tailored diffusion model renders this discrete Action Language into continuous, high-fidelity human motion. We now describe each of these stages.

\subsection{The Thinking Stage: Linguistic Motion Reasoning}

\begin{figure}[htbp]
\centering
\includegraphics[width=\linewidth]{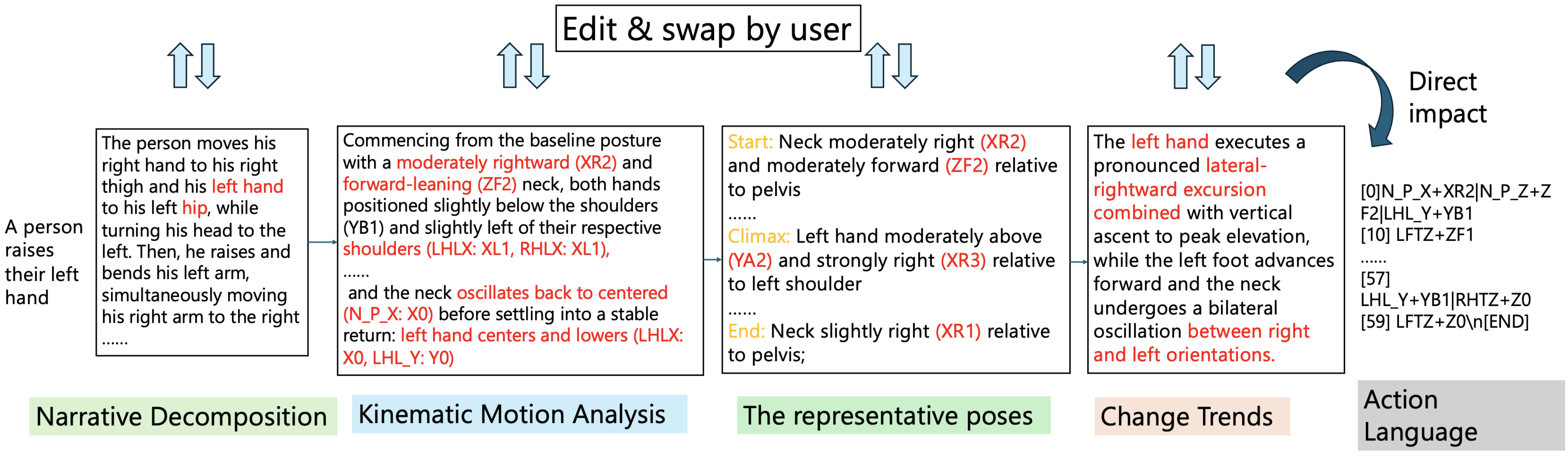}
\caption{\textbf{The Thinking Stage}: We define four distinct cognitive stages to govern the action generation process.}
\label{fig:thinking}
\end{figure}

Given a user prompt, the LLM generates a \texttt{<think>} block that serves as a transparent, editable bridge between abstract linguistic instructions and concrete Action Language tokens. Rather than mapping text directly to a black-box latent space, this stage requires the LLM to explicitly reason about spatial-temporal body kinematics that will eventually be written in Action Language. From that perspective, the reasoning process must consider: (1) how individual limbs move over time, (2) how these movements can be described using Action Language, (3) the key representative poses throughout the motion, and (4) the global temporal dynamics (i.e., change trends) of the entire sequence. As illustrated in the Fig.~\ref{fig:thinking}, we therefore structure the "thinking block" into four interpretable components that address these considerations:
\begin{itemize}
\item \textbf{Narrative Decomposition: Translating coarse motion descriptions into fine-grained limb articulations:} The first step of the Chain-of-Thought is to translate complex, abstract, and vague motion descriptions from the user input (e.g., "a person dancing happily") into objective, limb-level detailed descriptions in plain natural language. We formulate this part of the training data directly using Motion Scripts provided by MG-MotionLLM~\cite{wu2025}. This provides a detailed, human-readable baseline that temporally aligns the sequence of actions.
\item \textbf{Kinematic Motion Analysis: Writing the pseudo-code of Action Language:} Subsequently, the model begins an initial deliberation on planning the motion in the words of Action Language. Rather than requiring the model to generate every frame or details, this step describes the kinematic change using the Action Language features. The model first records the most straightforward or direct joint relative with this motion; for instance, if the first think stage determined that the left hand side should be raised first, the model specifies the corresponding joints and their target positions in this section.
\item \textbf{The representative poses: Defining the motion intensity of critical frames:} Subsequently, the model deliberates on the intensity and energy distribution across the onset, climax, and resolution of the motion. For instance, it determines whether a basketball jump requires a deep squat or a subtle knee bend, thereby establishing the overall tension of the movement. At this stage, the model explicitly specifies the maximum extension and spatial limits for the core joints involved in the action, as well as the boundary states of the start and end points.
\item \textbf{Change Trends: Summarizing the overall motion trend:} Finally, the model summarizes the overall execution of the movement. Unlike the preceding steps that focus on spatial amplitudes and joint limits, this deliberation centers on the global velocity trends of the motion. After determining the temporal pacing and speed at which the entire movement will unfold, the model proceeds to the actual synthesis stage.
\end{itemize}

The Thinking stage transforms text-to-motion generation from a predictive regression task into a structured, language-guided compiling process. Beyond empowering users with edit ability where updating explicit variables in the \texttt{<think>} block (e.g., "make the climax lean further left") seamlessly propagates to the final movement---this step-by-step reasoning fundamentally enhances the generative robustness of the synthesis pipeline. As shown in Fig.~\ref{fig:thinking}, users can modify the outputs by any of the four stages within the \texttt{<think>} block according to their needs and feed it back to the LLM, which then processes the revised script and output the corresponding Action Language. This pipeline relieves the diffusion model of high-level semantic planning; it only needs to explore within a drastically narrowed and highly probable kinematic space, enabling it to effortlessly render smooth, realistic, and physically grounded motion.

\subsection{The Planning Stage: Action Language Generation}

\begin{figure}[htbp]
\centering
\includegraphics[width=\linewidth]{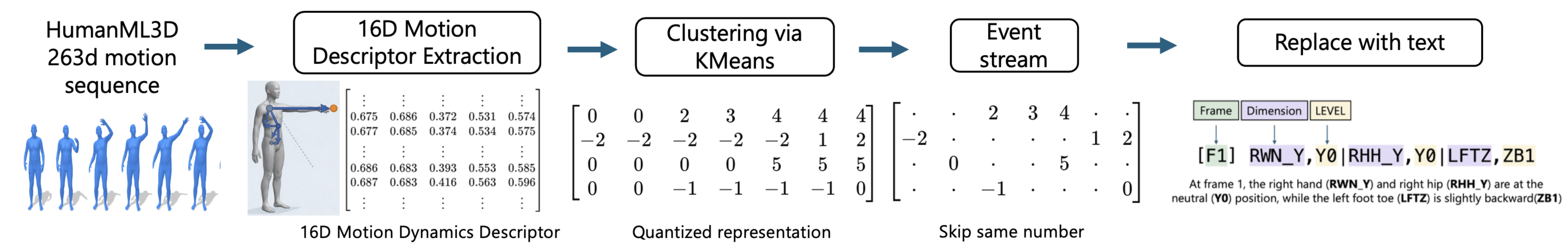}
\caption{\textbf{Action Language Encoding}: Framework for discretizing continuous motion dynamics into event tokens and structured text descriptions.}
\label{fig:action_language}
\end{figure}

We now describe our Action Language, which is the representation that bridges the LLM and our diffusion-based motion synthesis scheme. We next describe how the LLM is fine-tuned for producing the Action Language model.

\paragraph{Action Language Encoding} We define an Action Language--a structured, symbolic representation that expresses human motion as a sequence of discrete events. As shown in Fig.~\ref{fig:action_language}, each event is encoded as a 16-dimensional vector of interpretable motion descriptors that discretely describe the joint coordination/height and front-back balance extracted from PoseScript~\cite{delmas2025}. This representation functions as a linguistic abstraction of the pose and motion, bridging the narrative \texttt{<think>} reasoning and the continuous physical motion domain. In contrast to numerical pose parameters, Action Language captures how a motion evolves kinematically, providing a compact, interpretable, and executable motion script.

\textit{Body Part and Intensity Discretizations}\quad Our framework utilizes a 16-dimensional (16D) vector of interpretable motion descriptors. Rather than modeling every anatomical joint, this 16D representation focuses strictly on the relationship between core anchor points and end effectors, quantified by 4 to 9 discrete, qualitative levels. Specifically, it tracks exactly 16 relative 3D spatial variables: (1) Core Spine (2 dimensions: the lateral and sagittal distances of the neck relative to the pelvis); (2) Upper Limbs (6 dimensions: the X, Y, and Z spatial vectors of the left and right hands relative to their respective shoulders); (3) Lower Limbs (6 dimensions: the X, Y, and Z spatial vectors of the left and right feet relative to their respective hips); and (4) Environmental Contact (2 dimensions: the absolute vertical distance of both feet to the ground). By omitting intermediate joints (e.g., elbows and knees) and relying entirely on these 16 relative spatial vectors between limb roots and extremities, this highly compact skeletal framework provides sufficient kinematic data to define the core semantics of a posture.

As shown in Fig.~\ref{fig:action_language}, these continuous values are quantized by K-Means clustering. To enable the LLM to effectively process these continuous kinematics, we must bridge the modality gap by translating numerical scales into qualitative, text-compatible descriptors (e.g., ``far,'' ``close,'' ``high,'' ``low''). However, spatial concepts like ``far'' or ``near'' are inherently relative, subjective, and task-dependent. If the boundaries for these descriptive bins were uniformly preset by human heuristics, it would inevitably create a highly skewed distribution---where some states appear extremely frequently and others rarely occur. This severe class imbalance is highly detrimental to the LLM; because LLMs fundamentally operate by computing the probability distribution of the next token, an arbitrarily skewed vocabulary would severely bias the autoregressive generation process.

To resolve this subjectivity and mitigate the class imbalance, we employ data-driven K-Means clustering on the HumanML3D~\cite{guo2022} dataset to discover the objective kinematic states of each 16D descriptor. By clustering these features dynamically, the quantized intensity levels naturally conform to the true statistical distribution of human movement. For each feature, the most frequent cluster center establishes the baseline (neutral) value, while the remaining distribution is mapped into 3 to 8 discrete levels based on clustering boundaries. This approach ensures that the qualitative adjectives are grounded in objective data boundaries, providing a balanced and robust target distribution that optimizes the training efficiency of the LLM.

Furthermore, to prevent rapid state oscillations when kinematic values hover near quantization thresholds, we implement a dual-stabilization mechanism: a numerical soft boundary (hysteresis margin) and a multi-frame confirmation rule (requiring a new state to persist for at least three consecutive frames). This filtering effectively strips away noise, ensuring a clean, temporally coherent, and highly sparse sequence of Action Language tokens.

For describing the motion by Action Language, rather than densely representing all 16 dimensions at every frame ($16 \times T$ tokens), we employ an event-driven sparse representation, where a new token is generated strictly when a state transition occurs (see Fig.~\ref{fig:action_language}, Event stream). This temporal compression aligns perfectly with the textual modality: humans describe actions as a sequence of state changes rather than frame-by-frame continuous curves. To recover the full $16 \times T$ matrix, simply fill in unspecified dimensions by copying the values from the previous frame before feeding the data to the diffusion model. This essentially lossless reconstruction not only reduces the output sequence length but also conserves valuable context window capacity.

\subsection{Motion Synthesis Stage: Motion Execution Engine}

\begin{figure}[htbp]
\centering
\includegraphics[width=0.9\linewidth]{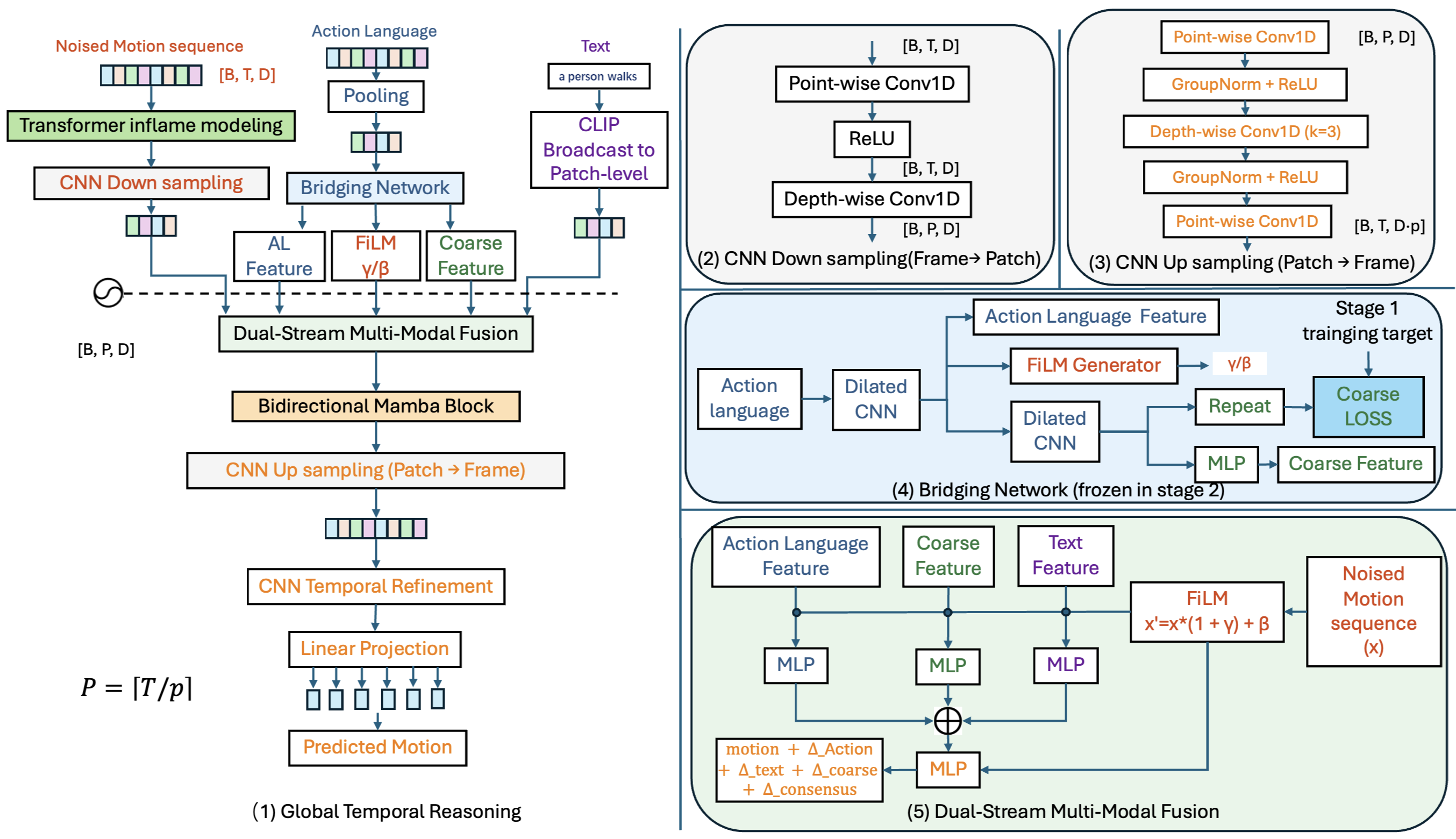}
\caption{\textbf{Motion Execution Engine architecture.}}
\label{fig:mee}
\end{figure}

We now describe the Motion Synthesis stage where Motion Execution Engine (MEE) converts the symbolic, semantically grounded Action Language into continuous human motion. Unlike prior text-conditioned diffusion models, our executor must interpret structured semantic constraints rather than free-form embeddings. This requires preserving the rough structure encoded in Action Language while still allowing stylistic refinement from text. The foundational framework is borrowed from Light-T2M~\cite{zeng2024}. This work employs a highly efficient pipeline: it first down-samples the motion sequence into patch-level representations, applies bidirectional Mamba blocks for global temporal modeling, and finally up-samples the features back to the motion space. This efficient architectural design yields high quality motion with minimal computational overhead. While pure temporal models excel at inter-frame dynamics, they struggle with the precise intra-frame structural constraints demanded by our Action Language. Therefore, as illustrated in the overall framework (see Fig.~\ref{fig:mee}), we overhaul the baseline to effectively handle multi-conditional information. The entire generative pipeline is detailed as follows:

\textbf{Transformer in-frame modeling}: While our temporal backbone (Mamba) excels at modeling inter-frame dynamics, executing highly constrained motions requires precise in-frame joint coordination, such as that between the hands, feet, legs, and torso. To achieve such effects without introducing prohibitive computational overhead, we introduce a in-frame Transformer. Specifically, we use CNNs to mix and organize the dimensions belonging to the same joint into structurally meaningful tokens: (1) $22$ distinct Joint Tokens; (2) a dedicated Root Token; and (3) a Contact Token encapsulating the 4D foot-ground collision states. Tokens are then fed into the Transformer. The capacity of the Transformer is ($1$ layer, $4$ attention heads, $d = 128$). The Transformer strictly focuses on the intra-frame kinematic relationships across these $24$ topological tokens, while the subsequent Mamba blocks remain solely dedicated to inter-frame temporal modeling.

\textbf{Action Language-Guided Bridging Network}: To effectively integrate our custom Action Language into the generative pipeline, we propose a specialized conditioning module termed the ``Bridging Network.'' as shown in Fig.~\ref{fig:mee} part (4). Because our discrete Action Language (16D) is calculated from the 263-dimensional (263D) kinematic representation used in HumanML3D, an intrinsically direct and stable inverse mapping exists between them. Therefore, we first employ a lightweight sub-network to directly predict a rough 263D full representation solely from the 16D discrete representation, which we call \emph{coarse motion prior}. Because this coarse motion prior most closely approximates the diffusion model's ultimate training target (the full 263D representation), it serves as a highly explicit anchor right at the onset of generation. Consequently, instead of blindly exploring a vast and unconstrained generative space, the diffusion model only needs to refine this coarse prior based on the remaining conditioning signals. Specifically, the Bridging Network embeds the 16D discrete tokens into continuous features and utilizes Dilated 1D Convolutions to capture temporal dependencies. From these temporal features, a dedicated decoder predicts the coarse 263D pose. Rather than serving merely as a simple initialization, this prior is projected into stage-specific representations and directly concatenated with the intermediate hidden states within each layer of the main generative network. Simultaneously, the Bridging Network generates adaptive FiLM parameters (scale and shift) to further modulate the generative stream. When training the mamba network, the Bridging Network has evolved into a fixed guide that extracts and provides Stable Conditioning Priors. Both its output, the 263D pose feature and the extracted FiLM modulation parameters serve as read-only structured guidance. This setup assists the main network in focusing on refining the final generation quality, preventing parameter degradation or oscillations while the main network is being tuned.

\textbf{Residual Multi-Modal Fusion}: As shown in Fig.~\ref{fig:mee} part (5). To integrate input text, coarse motion prior, and raw discrete Action Language (16D) without overwhelming any single modality, we employ a residual multi-modal fusion mechanism rather than raw concatenation. The reason we still inject the raw discrete Action Language even after obtaining the coarse motion prior is to prevent any information loss or errors that may have occurred during the frozen Bridging Network. To maintain full informational integrity, we re-introduce the raw Action Language to the diffusion model as a direct reference.

First, the intermediate motion features are modulated by the Bridging Network via FiLM, resulting in $\mathbf{H}_{\text{FiLM}}$. Meanwhile, the heterogeneous conditioning signals---Action Language ($\mathbf{c}_{\text{16D}}$), text embedding ($\mathbf{c}_{\text{text}}$), and coarse motion prior ($\mathbf{c}_{\text{coarse}}$)---are independently projected into a shared latent sub-space via dedicated Multi-Layer Perceptrons (MLP$_i$). To reconcile potential modality conflicts and distill a unified update, these projected conditioning are element-wise summed and subsequently processed by a joint consensus network (MLP$_{\text{cons}}$).

The final fusion is formulated as a residual update to the modulated motion features:
\begin{equation}
\mathbf{\Delta}_{\text{fused}} = \mathrm{MLP}_{\text{cons}}\Big(\mathrm{MLP}_1(\mathbf{c}_{\text{16D}}) \oplus \mathrm{MLP}_2(\mathbf{c}_{\text{text}}) \oplus \mathrm{MLP}_3(\mathbf{c}_{\text{coarse}})\Big)
\label{eq:fusion}
\end{equation}
This residual formulation treats the aggregated conditioning as an incremental refinement over the motion state, allowing Action Language to tightly govern structural boundaries, text to adjust nuanced style, and coarse motion priors to enforce base physical continuity.

\FloatBarrier
\section{Experiments}

\subsection{Datasets}

We evaluate our proposed framework on two leading text-to-motion datasets: \textbf{HumanML3D}~\cite{guo2022}, \textbf{KIT-ML}~\cite{plappert2016}. \textbf{HumanML3D} is currently the most widely adopted 3D human motion dataset, comprising 14,616 motion clips and 44,970 text descriptions. \textbf{KIT-ML} contains 3,911 motion sequences with 6,278 text annotations. Our test set splits and evaluation metrics strictly follow previous works, adhering to standard practices in the field~\cite{guo2024,jiang2023,zeng2024}.

\subsection{Implementation Details}

\textbf{Definition of Terms}: We denote \textbf{LoFA-T2T2M} as the entire process where the LLM receives raw text, generates a Chain of Thought and Action Language, and then passes them to the \textbf{Motion Execution Engine (MEE)} to generate motions. \textbf{MEE (GT AL + text)} refers to independently testing by giving the ground truth Action Language, reconstruction error of the MEE when decoding Action Language. Similar to the reconstruction error of a VAE decoder. \textbf{MEE (Text-Only)} refers to our MEE diffusion model being trained only on text without Action Language.

\textbf{Motion Large Language Model}. We fine-tune Qwen3-0.6B (expanded token list with 55 motion tokens for the 16D Action Language) using LLaMA-Factory~\cite{zheng2024}. We apply full-parameter SFT ($LR = 10^{-4}$, cosine decay, batch size 128) on two 80GB A100 GPUs for 15 epochs. We construct multi-task instructions using coarse descriptions as primary inputs: text-to-motion (enumerating all combinations by selecting 0, 1, 2, or 3 Thinking Chain procedures and transferring them to the user input), motion-to-text, and motion completion (predicting full sequences from partial inputs). If only use SFT may inherit teacher-induced bias/mismatch in prepared thinking content. To mitigate this teacher bias and directly align the planner with motion-space fidelity, we further fine-tune only the LLM with GRPO ($LR = 5 \times 10^{-5}$, $0.5$ epochs) while freezing the MEE. For each prompt, the LLM samples three Action Language candidates, which are converted into motions by the frozen MEE and scored by their MSE to the ground-truth motion. Rewards are min-max normalized using statistics estimated from $1000$ sampled rollouts. We employ Qwen3-30B-A3B to prepare the dataset by directly reading the Action Language.

\textbf{Motion Execution Engine.} Variants with and without text are trained with learning rate $4 \times 10^{-4}$, cosine annealing, and batch size 2048 for 600 epochs; the top five FID checkpoints are retained.

\subsection{Quantitative Results}

\textbf{Test on HumanML3D}\quad On HumanML3D, our full ``think-plan-act'' pipeline, \textbf{LoFA-T2T2M}, achieves an FID of \textbf{0.143}, substantially outperforming prior LLM-based motion generation methods, including CoMo (0.262), MotionGPT (0.232), and MG-MotionLLM (0.303). Beyond generation fidelity, LoFA-T2T2M also maintains strong semantic consistency, with competitive R-Precision scores (0.514/0.704/0.798 for Top-1/2/3) and a diversity score of \textbf{9.742}, indicating that our explicit reasoning pipeline improves motion quality without sacrificing motion richness. \textbf{Motion Comprehension and Captioning} LoFA-T2T2M also shows clear advantages in motion understanding. On the HumanML3D captioning benchmark, it achieves the best Top-1/Top-3 R-Precision (\textbf{0.610}/\textbf{0.903}), the lowest MM-Dist (\textbf{2.564}), and the highest BertScore (\textbf{40.6}) among compared methods, outperforming MotionGPT and MG-MotionLLM by a clear margin. These results suggest that converting continuous motion into an explicit and readable Action Language not only benefits generation, but also provides a stronger semantic interface for motion comprehension and language grounding. \textbf{Cross-Dataset Generalization on KIT-ML.} Because we use the descriptive text provided by MG-MotionLLM, we are only able to evaluate our modifications to Light-T2M on the KIT dataset. Evaluating standalone capacity, MEE (Text-Only) achieves a 0.158 FID on KIT-ML. This surpasses modern continuous baselines like MoMask, demonstrating robust cross-dataset generalization. This indicates the effectiveness of our MEE architecture.

\begin{table}[t]
\centering
\caption{\textbf{Quantitative comparison on HumanML3D and KIT-ML.} \textbf{Bold} marks the best result and \underline{underline} the second-best among compared methods. Real motion is a reference and is not ranked.}
\label{tab:main}
\small
\setlength{\tabcolsep}{4pt}
\begin{tabular}{l|cccccc}
\toprule
\multirow{2}{*}{Methods} & \multirow{2}{*}{FID$\downarrow$} & \multicolumn{3}{c}{R-Precision$\uparrow$} & \multirow{2}{*}{MM Dist.$\downarrow$} & \multirow{2}{*}{Diversity$\uparrow$} \\
 & & Top-1 & Top-2 & Top-3 & & \\
\midrule
\multicolumn{7}{c}{\textbf{HumanML3D}} \\
\midrule
Real Motion & 0.002$\pm^{.000}$ & 0.511$\pm^{.003}$ & 0.703$\pm^{.003}$ & 0.797$\pm^{.002}$ & 2.974$\pm^{.008}$ & 9.503$\pm^{.085}$ \\
CoMo~\cite{huang2024b} & 0.262$\pm^{.004}$ & 0.502$\pm^{.002}$ & 0.692$\pm^{.007}$ & 0.790$\pm^{.002}$ & 3.032$\pm^{.015}$ & \underline{9.936}$\pm^{.066}$ \\
MotionGPT~\cite{jiang2023} & 0.232$\pm^{.008}$ & 0.492$\pm^{.003}$ & 0.681$\pm^{.003}$ & 0.778$\pm^{.002}$ & 3.096$\pm^{.008}$ & 9.528$\pm^{.071}$ \\
MotionGPT2~\cite{wang2024} & 0.191$\pm^{.008}$ & 0.496$\pm^{.003}$ & 0.691$\pm^{.003}$ & 0.782$\pm^{.002}$ & 3.096$\pm^{.008}$ & 9.86$\pm^{.026}$ \\
MoMask~\cite{guo2024} & \underline{0.045}$\pm^{.000}$ & \textbf{0.521}$\pm^{.000}$ & \textbf{0.713}$\pm^{.000}$ & \textbf{0.807}$\pm^{.000}$ & \underline{2.958}$\pm^{.000}$ & - \\
Light-T2M~\cite{zeng2024} & \textbf{0.040}$\pm^{.002}$ & 0.511$\pm^{.003}$ & 0.699$\pm^{.002}$ & 0.795$\pm^{.002}$ & 3.002$\pm^{.008}$ & 9.540$\pm^{.035}$ \\
MG-MotionLLM~\cite{wu2025} & 0.303$\pm^{.010}$ & \underline{0.516}$\pm^{.002}$ & \underline{0.706}$\pm^{.002}$ & \underline{0.802}$\pm^{.003}$ & \textbf{2.952}$\pm^{.009}$ & \textbf{9.960}$\pm^{.073}$ \\
\midrule
\rowcolor{oursrow} LoFA-T2T2M (Ours) & 0.143$\pm^{.002}$ & 0.514$\pm^{.002}$ & 0.704$\pm^{.002}$ & 0.798$\pm^{.002}$ & 3.0192$\pm^{.006}$ & 9.742$\pm^{.075}$ \\
\midrule
\multicolumn{7}{c}{\textbf{KIT-ML}} \\
\midrule
ReMoDiffuse~\cite{zhang2023b} & \textbf{0.155}$\pm^{.006}$ & 0.427$\pm^{.014}$ & 0.641$\pm^{.004}$ & 0.765$\pm^{.055}$ & 2.814$\pm^{.012}$ & \textbf{10.8}$\pm^{1.05}$ \\
MoMask~\cite{guo2024} & 0.204$\pm^{.011}$ & \underline{0.433}$\pm^{.007}$ & \underline{0.656}$\pm^{.005}$ & \underline{0.781}$\pm^{.005}$ & \textbf{2.779}$\pm^{.022}$ & -- \\
\midrule
\rowcolor{oursrow} MEE (Text-Only) & \underline{0.158}$\pm^{.015}$ & \textbf{0.439}$\pm^{.006}$ & \textbf{0.660}$\pm^{.009}$ & \textbf{0.788}$\pm^{.008}$ & \underline{2.796}$\pm^{.019}$ & \underline{10.1}$\pm^{.46}$ \\
\bottomrule
\end{tabular}
\end{table}

\begin{table}[t]
\centering
\caption{\textbf{Motion captioning results} on the HumanML3D~\cite{guo2022} test set. We \textbf{bold} the best result and \underline{underline} the second-best one. Our model exceeds the previous methods on most metrics.}
\label{tab:caption}
\small
\begin{tabular}{lccccc}
\toprule
\multirow{2}{*}{Methods} & \multicolumn{2}{c}{R-Precision $\uparrow$} & \multirow{2}{*}{MM-Dist $\downarrow$} & \multirow{2}{*}{Bleu@4 $\uparrow$} & \multirow{2}{*}{BertScore $\uparrow$} \\
\cmidrule(lr){2-3}
 & Top-1 & Top-3 & & & \\
\midrule
Real & 0.523 & 0.828 & 2.901 & - & - \\
\midrule
TM2T~\cite{guo2022b} & 0.516 & 0.823 & 2.935 & 7.00 & 32.2 \\
MotionGPT~\cite{jiang2023} & 0.543 & 0.827 & 2.821 & \textbf{12.47} & 32.4 \\
MG-MotionLLM~\cite{wu2025} & \underline{0.592} & \underline{0.866} & \underline{2.581} & \underline{8.06} & \underline{36.7} \\
\midrule
\rowcolor{oursrow} LoFA-T2T2M (Ours) & \textbf{0.610} & \textbf{0.903} & \textbf{2.564} & 7.79 & \textbf{40.6} \\
\bottomrule
\end{tabular}
\end{table}

\subsection{Qualitative Results}

\begin{figure}[htbp]
\centering
\includegraphics[width=\linewidth]{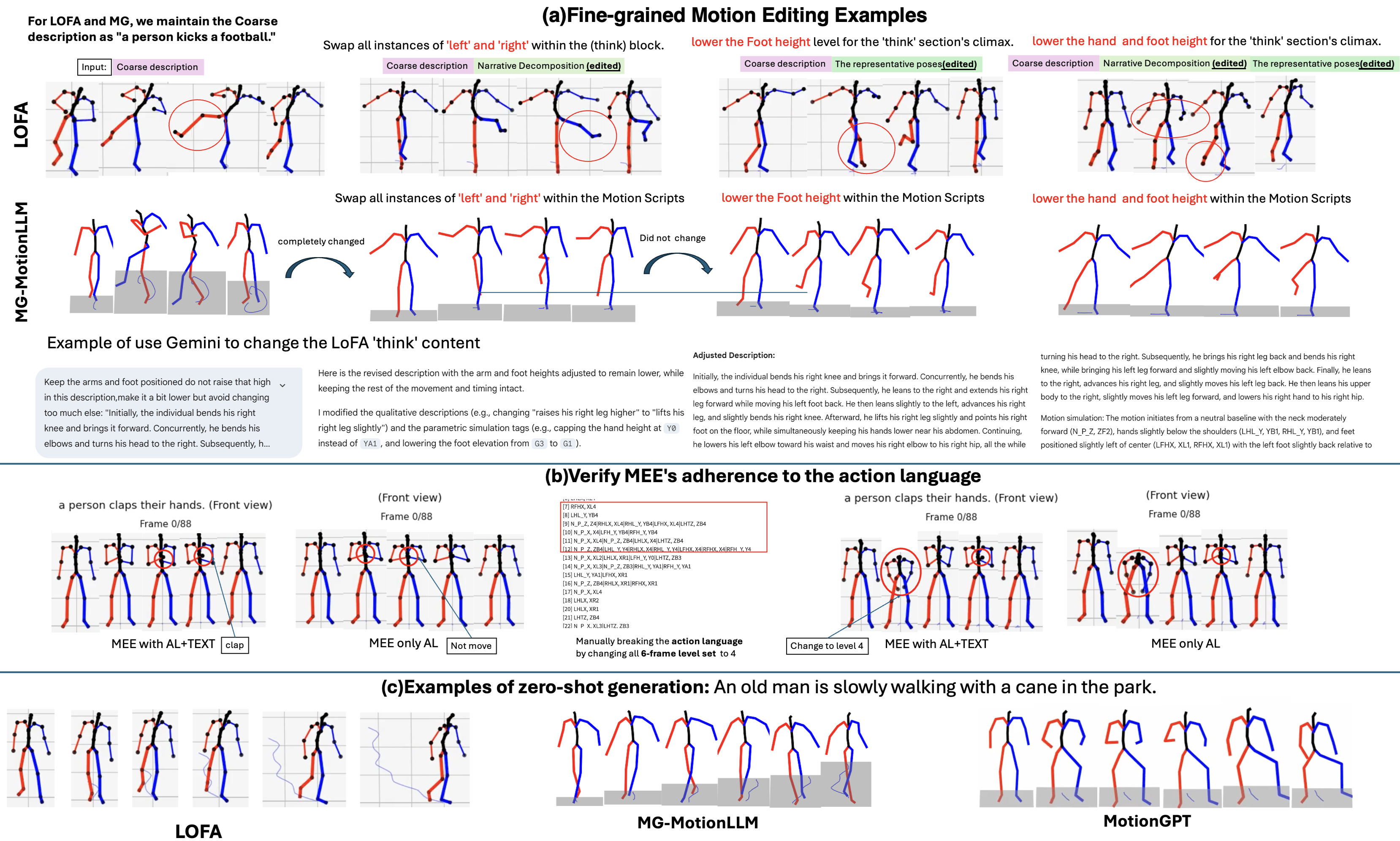}
\caption{\textbf{Qualitative results.}}
\label{fig:qualitative}
\end{figure}

As shown in Figure~\ref{fig:qualitative} part (a), our framework demonstrates superior fine-grained motion editing capabilities. Many existing editing pipelines rely on complex, multi-stage generation processes that often yield modified motions lacking necessary correlation with the original sequence. Furthermore, even among unified models, the prevalent use of black-box VAE token compression leaves users with no direct control mechanisms other than blindly modifying the coarse input description. Because it is impossible to grasp how a specific text prompt maps to a particular VAE sequence, precise spatial interventions remain unachievable.

In contrast, our approach utilizes a fully transparent and interpretable reasoning process. By explicitly generating a structured Action Language, we allow users to modify specific segments of the model's internal plan, resulting in significantly higher controllability. Instead of relying on ambiguous prompts like `lower the foot slightly,' users can directly and explicitly set a foot's state level from 2 to 1. Additionally, due to the superior readability of our Action Language, these scripts can be seamlessly fed into powerful, closed-source LLMs for automated analysis and modification, making the editing process exceptionally convenient and practical.

As shown in Figure~\ref{fig:qualitative} part (b), we tested the sensitivity of the Motion Execution Engine (MEE) to both Action Language and text. It can be observed that when using only Action Language, MEE is able to construct the human body framework based on the specified ``gears'' (quantized states). However, due to the lack of text, subtle and highly detailed movements---such as clapping, where both hands move within the same level---are not expressed. Furthermore, after manually perturbing the Action Language, we observed that the diffusion model indeed performed the corresponding movements within the corrupted frames while maintaining consistency across the others. This demonstrates the excellent design of our Bridging Network: the diffusion model utilizes the Action Language as a structural framework and uses text to perform fine-grained refinements.

As shown in Figure~\ref{fig:qualitative} part (c), our Chain-of-Thought reasoning also enables the processing of more robust inputs; the model possesses sufficient ``buffer space'' to transform highly diverse user text into actual motions. Ours is the only model that successfully integrates the concepts of a cane, an elderly individual, and walking into a single, coherent action.

\subsection{Ablation Study}

\begin{table}[t]
\centering
\caption{\textbf{Ablation Study.} Analysis of the proposed training scheme, Action Language dimensions, and Motion Execution Engine modules.}
\label{tab:ablation}
\small
\begin{tabular}{clcccccc}
\toprule
\multirow{2}{*}{Row} & \multirow{2}{*}{Methods} & \multirow{2}{*}{FID $\downarrow$} & \multicolumn{3}{c}{R-Precision $\uparrow$} & \multirow{2}{*}{MM Dist. $\downarrow$} & \multirow{2}{*}{Diversity $\uparrow$} \\
\cmidrule(lr){4-6}
 & & & Top-1 & Top-2 & Top-3 & & \\
\midrule
A & LoFA-T2T2M w/o think & 0.213 & 0.481 & 0.685 & 0.774 & 3.147 & 9.593 \\
B & LoFA-T2T2M diverge think & 0.154 & 0.451 & 0.633 & 0.734 & 3.322 & 9.611 \\
\midrule
C & MEE (GT 77D AL+Text) & 0.010 & 0.511 & 0.703 & 0.797 & 2.973 & 9.503 \\
D & LoFA-T2T2M (26D AL) & 0.182 & 0.458 & 0.670 & 0.767 & 3.002 & 9.542 \\
E & MEE (GT 26D AL+Text) & 0.018 & 0.512 & 0.701 & 0.796 & 2.974 & 9.525 \\
\midrule
F & MEE w/o Transformer in-frame modeling & 0.031 & 0.512 & 0.699 & 0.796 & 2.975 & 9.511 \\
G & MEE w/o Bridging Network & 0.036 & 0.519 & 0.711 & 0.804 & 2.891 & 9.621 \\
H & MEE w/o Residual Multi-Modal Fusion & 0.442 & 0.461 & 0.649 & 0.726 & 3.254 & 8.956 \\
\midrule
\rowcolor{oursrow} I & MEE (GT 16D AL+Text) & 0.026 & 0.512 & 0.701 & 0.796 & 2.974 & 9.525 \\
\rowcolor{oursrow} J & MEE (Text-Only) & 0.036 & 0.508 & 0.699 & 0.792 & 3.001 & 9.470 \\
\rowcolor{oursrow} K & LoFA-T2T2M (Ours) & 0.143 & 0.514 & 0.704 & 0.798 & 3.0192 & 9.742 \\
\bottomrule
\end{tabular}
\end{table}

To evaluate the effectiveness of the proposed training scheme, Table~\ref{tab:ablation} analyzes the impact of each stage across three key components: \textbf{CoT Preparation (Rows A-B):} The design of Chain-of-Thought reasoning is critical for inference-time stability. During CoT dataset preparation, exposing the LLM to the original descriptive text introduces preconceived hallucinations and systematic drift, making the reasoning process overly sensitive to text emphasis. At the same time, removing the chain of thought leads to a significant performance drop. \textbf{Action Language Dimension (Rows C-E):} The full 77D PoseScript~\cite{delmas2025} representation frequently exceeds Qwen3's 32k token limit, rendering it unusable. We tried a 26-dimension version retaining only Relative Position posecodes~\cite{delmas2025}, and a further refined 16-dimension version where 10 redundant dimensions were removed to ensure internal decoupling. The results indicate that the dimensions do not conflict with one another, and the decoupled 16-dimensional representation yields the best overall performance. \textbf{Motion Execution Engine (Rows F-H):} Ablating MEE modules confirms their individual necessity. \emph{Transformer-in-Frame} modeling relieves Mamba's spatial modeling burden, allowing it to focus exclusively on temporal sequences. Without the \emph{Bridging Network}, text styles overpower the Action Language framework, causing metrics to unhealthily exceed the ground truth. Finally, replacing \emph{Residual Multi-Modal Fusion} with direct concatenation causes training oscillation and convergence failure.

\subsection{User Study}

\begin{figure}[htbp]
\centering
\includegraphics[width=\linewidth]{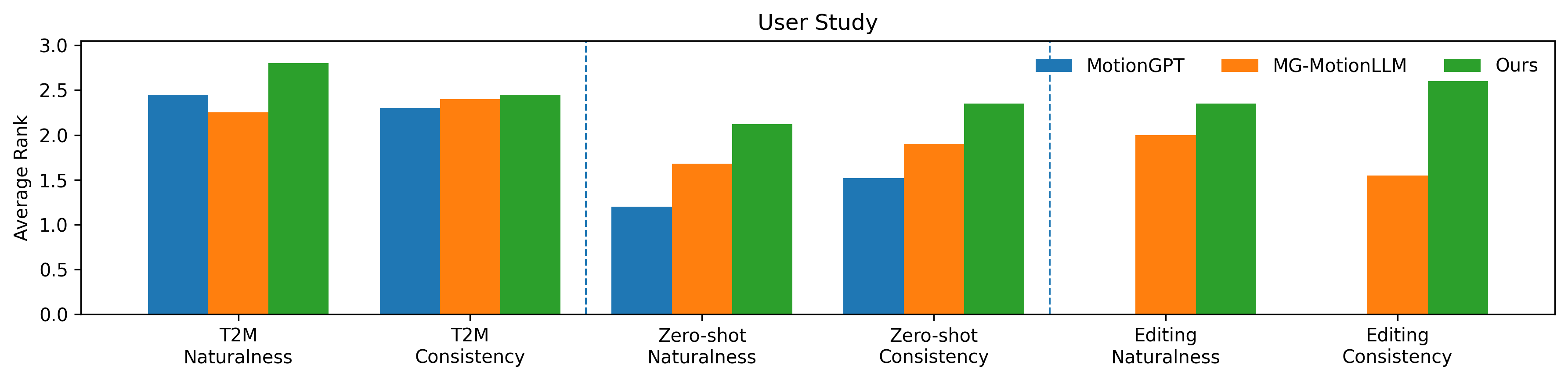}
\caption{\textbf{User Study.}}
\label{fig:user_study}
\end{figure}

We conducted a user study with 22 participants to evaluate motion naturalness, text-motion consistency across 40 video samples (20 from the HumanML3D~\cite{guo2022} test set, 10 zero-shot examples from GotoZero~\cite{fan2025}, and 10 edited HumanML3D motions involving mid-sequence additions and joint adjustments). As MotionGPT~\cite{jiang2023} lacks support for motion editing, it was excluded from the evaluation on editing tasks. Comparing our approach with two LLM-based methods (MG-MotionLLM~\cite{wu2025} and MotionGPT~\cite{jiang2023}), participants rated randomized videos on a 1-3 scale, where higher is better. As shown in Fig.~\ref{fig:user_study}, our approach performs well, particularly better in editing tasks.

\FloatBarrier
\section{Discussion and Conclusion}

LoFA reframes text-to-motion as an interpretable language-to-language reasoning stage before continuous motion synthesis. By replacing black-box VAE latents with an explicit Action Language, it bridges user intent and kinematics while enabling fine-grained editing. Future work involves integrating multi-modal spatial context---such as complex scene geometry or physical obstacles---into the explicit reasoning stage of the LLM, which holds significant potential for advancing environment-aware and highly interactive text-to-motion generation technologies.

\end{document}